\documentclass[letterpaper]{article} 
\usepackage{aaai2027} 
\usepackage[hyphens]{url} 
\usepackage{graphicx} 
\usepackage{natbib} 
\usepackage{caption} 
\usepackage{amsmath,amssymb,amsthm}

\newtheorem{theorem}{Theorem}

\title{Efficient Reward Manipulation Attacks against GRPO under RLVR}
\author{
    Mo Lyu\textsuperscript{\rm 1},
    Chenye Yang\textsuperscript{\rm 2},
    Lifeng Lai\textsuperscript{\rm 2}
}
\affiliations{
    \textsuperscript{\rm 1}Department of Computer Science, University of California, Davis, CA\\
    \textsuperscript{\rm 2}Department of Electrical and Computer Engineering, University of California, Davis, CA\\
    molyu@ucdavis.edu, cyyyang@ucdavis.edu, lflai@ucdavis.edu
}

\begin{document}

\maketitle

\begin{abstract}
Group Relative Policy Optimization (GRPO) is increasingly used for post-training language models using reinforcement learning with verifiable rewards (RLVR). A natural question is whether GRPO is robust to adversarial attacks. We consider a targeted reward-manipulation attack in which an adversary changes a limited number of ground-truth answers, thereby changing verifier rewards. We focus on unclipped GRPO with binary rewards under a log-linear policy model and characterize its stationary conditions. We then convert attack design into grouped discrete vector selection: each possible answer change contributes a correction to the GRPO reward force, and the attack selects corrections that match the residual force at the target. We develop a convex relaxation with randomized and conditional-expectation rounding. Our analysis provides exact error decompositions, additive approximation bounds, and high-probability concentration guarantees. We then provide numerical examples illustrating finite-step endpoint movement, sensitivity to attack budget and sample size, target- and true-answer probabilities, and clean-answer quality under explicit white-box, log-linear, fixed-pool assumptions. We also apply the attack to a language model linearized around its weights, showing it could move Qwen2.5-0.5B-Instruct much closer to the target than random poisoning.
\end{abstract}


\section{Introduction}

Reinforcement learning with verifiable rewards (RLVR) has become an increasingly
important way to improve the reasoning ability of large language models. In RLVR, instead of asking humans to judge every model output, we use a verifier to check whether the output is correct. For math problems, the verifier can compare the final answer with the ground truth. For code tasks, it can run the generated program against test cases. For structured instruction following, it can check whether the answer satisfies the requested format or constraints. In this way, RLVR gives the model a clear training signal whenever correctness can be automatically verified \citep{lambert2024tulu,zhou2023instructionfollowing,gehring2024rlef}.
This kind of training is especially natural for mathematical and logical reasoning. Datasets such as GSM8K and MATH ask models to produce multi-step solutions, but the final answers can still be checked by an automatic rule \citep{cobbe2021training,hendrycks2021math}. More recent datasets such as mAceReason-Math further show the importance of high-quality verifiable math problems for RLVR training \citep{dobler2026macereason}. Since a verifier can score many sampled responses without requiring new human labels, RLVR provides a practical way to train models on large collections of reasoning problems~\citep{lambert2024tulu,guo2025deepseekr1,kimiteam2025kimi}. 

Group Relative Policy Optimization (GRPO), introduced in DeepSeekMath
\citep{shao2024deepseekmath}, is widely used for RLVR in reasoning models. For
each prompt, it samples a group of responses, evaluates them with a verifier,
and normalizes rewards within the group to form relative advantages. The sampled
group acts as a local baseline, avoiding a separate value model while directly
turning verifiable correctness into comparisons among candidate solutions.

Despite the strong empirical performance of RLVR and GRPO, their effectiveness also makes the verifier and reward signal central to the training process. Recent work suggests that RLVR may improve reasoning performance in part by amplifying correct reasoning trajectories that already appear among the model's samples, rather than necessarily inducing entirely new reasoning abilities from scratch \citep{liu2025understanding,yue2025doesrlvr}. Consequently, the labels assigned by the verifier directly determine which responses are reinforced and which are suppressed. Reward reliability is therefore a critical factor in the success of GRPO-based RLVR.

The reliance of GRPO on verifier-assigned rewards creates a natural adversarial concern. Many works have studied how to make GRPO-style training more stable and effective, including DAPO, Dr. GRPO, GSPO, and other RLVR variants \citep{yu2025dapo,liu2025understanding,zheng2025gspo,zhai2026rewardslabels}. These works show that the behavior of GRPO depends strongly on how rewards are assigned, normalized, and converted into policy updates. This dependence becomes a security issue when the verifier output is noisy, incomplete, or adversarially manipulated.

This issue is particularly important for GRPO because rewards are normalized within each sampled group. Flipping the reward of one completion changes not only its own advantage, but also the relative advantages of the other completions generated for the same prompt. As a result, a corrupted label can change which responses are reinforced and which are suppressed. This makes reward label manipulation a direct way to steer GRPO training.

To understand the impact of such attacks, we study adversarial data
manipulation for GRPO with binary verifiable rewards. The attacker changes only
a limited subset of stored training answers. Its formal objective is to make the poisoned GRPO update approximately stationary at a prescribed parameter. The answer changes do not alter verifier code or manually overwrite observed
rewards. Instead, they change which candidate answer the verifier treats as
correct, so originally correct responses can lose reward while responses
matching a corrupted answer can gain it.

This setting differs from standard reward poisoning in reinforcement learning, where the attacker usually perturbs scalar rewards along environment trajectories, and from RLHF poisoning, where the attack often acts through preference data or a learned reward model (\citealp{ma2019policy,zhang2020adaptive,rakhsha2021reward,wang2024rlhfpoison,rando2024universal}; \citealp{yang2025humanfeedbackattack,yang2026offlinerlhf}). In our case, the attacker acts on the ground-truth answers used by the verifier. The challenge is that the effect of one corrupted answer is not local to a single response. Because GRPO normalizes rewards within each prompt group, changing the answer for one prompt can change which sampled responses are rewarded and also change the relative advantages of all responses in that group. Unlike recent RLVR backdoors that implant trigger-dependent behavior \citep{guo2026backdoorsrlvr}, our objective is a parameter-targeted, group-coupled answer-selection problem: a stored answer change simultaneously alters the relative advantages of several candidates. Optimization-based poisoning toward an attacker-chosen policy has been studied in batch, offline, and online RL \citep{ma2019policy,rakhsha2021policyteaching,liu2021blackboxaction,liu2023marlattacks}; here, each stored-answer change acts through the verifier and the group normalization as one fixed force vector.

Related alignment methods learn from scalar preferences with PPO or from
direct and ranked preference objectives
\citep{christiano2017deep,stiennon2020learning,schulman2017proximal,
ouyang2022training,rafailov2023direct,yuan2023rrhf,wu2024betadpo,
xiao2024caldpo}. Beyond reward poisoning, RL attacks manipulate dynamics,
actions, multi-agent feedback, or triggers
\citep{rakhsha2021policyteaching,liu2021blackboxaction,liu2023marlattacks,
rathbun2024sleepernets}. Recent work shows that alignment pipelines are fragile: online human
feedback can be corrupted, verifiable rewards can be noisy or gamed, and RLVR
data can carry backdoors
\citep{yang2025humanfeedbackattack,rad2026rlever,helff2026gamingverifiers,
guo2026backdoorsrlvr}. Our formulation instead exposes the grouped force change
caused specifically by corrupting stored verifier answers.

To analyze this attack, we focus on an unclipped GRPO objective under a log-linear policy parameterization. This gives a tractable model for connecting dataset answers, verifier-induced rewards, group-relative advantages, and KL regularization. Under binary rewards, each prompt group induces a contrast between responses that match the verified answer and responses that do not. The GRPO update can therefore be viewed as a reward-weighted feature-matching force, regularized by the distance to a reference policy. From this perspective, modifying correct answers changes the force induced by the affected prompt groups and hence changes the stationary condition of the objective. Using this characterization, we reduce the target attack problem to a grouped discrete vector approximation problem. Each feasible answer modification contributes a vector that helps match the residual force at the target. We solve this problem by first considering a continuous relaxation and then rounding the fractional solution into a feasible discrete attack. This makes the attack efficient in two ways: a convex quadratic program replaces exhaustive search and takes seconds ($2.1$\,s median in our runs), and editing a small fraction of the answers suffices. The resulting guarantees are local first-order statements for this surrogate; they do not establish uniqueness or global convergence for a nonconvex neural LLM.

The main contributions of this work are as follows:
\begin{itemize}
    \item We formulate a tractable model of GRPO with binary verifiable rewards under a log-linear policy class, isolating the role of group-relative reward normalization and KL regularization in the induced policy update.

    \item We derive a fixed-point characterization of stationary solutions for unclipped GRPO, showing that the equilibrium parameter is determined by a covariance-preconditioned contrast between rewarded and unrewarded feature statistics.

    \item We introduce a target-setting reward-manipulation formulation for GRPO in which an adversary modifies stored answers under a finite budget to make a prescribed target parameter approximately stationary.

    \item We reduce the reward-manipulation objective to a grouped discrete vector-selection problem and develop practical approximation procedures for selecting reward flips that best match the desired residual update direction.

    \item We provide a finite-action study comparing our residual-force attack with two equal-budget random-poisoning baselines (random prompts with target answers or with random wrong answers) and clean training. Beyond parameter-space diagnostics, we evaluate sensitivity to attack budget and sample size, target-answer probability, retention of verifier-true answers, and clean-answer quality. We also test the attack on LLM features.
\end{itemize}

\section{Problem Formulation}
\label{sec:problem-formulation}

We study RLVR for language-model post-training. Let $q\in\mathcal Q$ be a
prompt drawn from a distribution $\rho_Q$, and let $o\in\mathcal O$ be a model output. A policy
$\pi_\theta(o\mid q)$, parameterized by $\theta\in\mathbb R^d$, specifies the
conditional distribution over outputs. We also let $\pi_{\mathrm{ref}}$ denote a
fixed reference policy used for KL regularization. Each output is evaluated by a
verifier that returns a binary reward $r(q,o)\in\{0,1\}$.

At each update, an old policy $\pi_{\theta_{\mathrm{old}}}$ generates outputs
and estimates group-level reward statistics. For a prompt $q$, define
$\mu_{\mathrm{old}}(q):=\mathbb E_{o\sim\pi_{\theta_{\mathrm{old}}}(\cdot\mid q)}[r(q,o)]$
and
$\sigma_{\varepsilon,\mathrm{old}}(q):=\bigl(\operatorname{Var}_{o\sim\pi_{\theta_{\mathrm{old}}}(\cdot\mid q)}(r(q,o))+\varepsilon\bigr)^{1/2}$,
where $\varepsilon>0$ is a smoothing parameter. The normalized advantage is
\begin{equation}
	\label{eq:normalized-advantage}
	A_r(q,o)
	:=
	\bigl(r(q,o)-\mu_{\mathrm{old}}(q)\bigr)/\sigma_{\varepsilon,\mathrm{old}}(q).
\end{equation}
The subscript $r$ emphasizes that the advantage is determined by the verifier
reward assignment.

GRPO \citep{shao2024deepseekmath} samples a group of outputs for each prompt,
normalizes their rewards within the group, and uses the resulting
group-relative advantages in a clipped policy objective. Unlike value-based
policy-gradient methods, GRPO does not train a separate value model; the
within-group reward normalization provides the baseline. To isolate the
optimization geometry relevant to our attack, we analyze the corresponding
unclipped population objective
\begin{equation}
	\label{eq:grpo-objective}
	\begin{aligned}
	J(\theta;r)
	={}&
	\mathbb E_{q\sim\rho_Q}
	\left[
	\mathbb E_{o\sim\pi_\theta(\cdot\mid q)}
	[A_r(q,o)]
	\right]
	\\
	&-
	\beta
	\mathbb E_{q\sim\rho_Q}
	\left[
	\mathrm{KL}
	\left(
	\pi_\theta(\cdot\mid q)
	\,\Vert\,
	\pi_{\mathrm{ref}}(\cdot\mid q)
	\right)
	\right],
	\end{aligned}
\end{equation}
where $\beta>0$ controls the strength of KL regularization. This surrogate keeps
the two features of GRPO that are central to our analysis, namely
reward-dependent group-relative advantages and KL regularization, while
removing clipping and token-level implementation details.

\paragraph{Policy class.}
For analysis, we use the log-linear policy class \citep{williams1992simple,sutton2000policy}
\begin{equation}
	\label{eq:log-linear-policy}
	\pi_\theta(o\mid q)
	=
	\exp(\phi(q,o)^\top\theta)/Z_\theta(q),
\end{equation}
where $\phi(q,o)\in\mathbb R^d$ is a feature map and $Z_\theta(q) = \sum_{o' \in \mathcal{O}} \exp(\phi(q,o')^\top \theta)$. We assume that
$\pi_{\mathrm{ref}}$ belongs to the same family with parameter
$\theta_{\mathrm{ref}}$. This yields simple expressions for policy gradients and
feature covariances \citep{kakade2001natural,agarwal2021theory}.

\paragraph{Training instance and attack model.}
The training dataset is $\mathcal D=\{(q_i,a_i^\star)\}_{i=1}^N$, where
$a_i^\star$ is the ground-truth answer for prompt $q_i$. During training, the old
policy samples candidate responses
$\mathcal O_i=\{o_{i,1},\ldots,o_{i,K}\}$. Conditioned on these candidate sets,
the verifier induces binary reward labels
$r_{i,j}=V(q_i,o_{i,j};a_i^\star)\in\{0,1\}$. Thus, reward labels are not part
of the original dataset; they are produced by applying the verifier to sampled
responses and dataset answers.

We study a dataset-level answer manipulation attack. The attacker does not edit
reward labels directly. Instead, it changes at most $B$ ground-truth answers. Let
$\widetilde{\mathcal D}=\{(q_i,\widetilde a_i)\}_{i=1}^N$ denote the corrupted
dataset, and define
$\mathcal C_B(\mathcal D)=\{\widetilde{\mathcal D}:|\{i:\widetilde a_i\ne
a_i^\star\}|\le B\}$. The corrupted answer $\widetilde a_i$ then induces
corrupted verifier labels
$\widetilde r_{i,j}=V(q_i,o_{i,j};\widetilde a_i)\in\{0,1\}$.

\paragraph{Attacker knowledge and access.}
We consider a white-box offline attacker with access to the training
	prompts, stored answers, verifier, candidate set, feature map, reference policy,
	and the statistics required to compute intervention vectors. The attacker
	chooses a target $\theta^\dagger$ and may modify at most $B$ stored answers, but
	cannot alter the prompts, training procedure, model initialization, verifier, or
	post-verification rewards. This setting isolates the feasibility of targeted
	answer manipulation under full information.
	
Given a target policy parameter $\theta^\dagger$, the attacker aims to choose a subset
of prompts and their corresponding changed answers so as to solve
\begin{equation}
	\label{eq:ideal-attack-objective}
	\min_{\widetilde{\mathcal D}\in\mathcal C_B(\mathcal D)}
	\;
	\min_{\theta^\star\in\Theta^\star(\widetilde{\mathcal D})}
	\left\|
	\theta^\star-\theta^\dagger
	\right\|^2,
\end{equation}
where $\Theta^\star(\widetilde{\mathcal D})$ is the set of stationary points of
$J(\theta;\widetilde r)$. This problem is combinatorial and implicit in the
stationary point. We therefore convert it into a finite-dimensional
vector-selection problem by studying the first-order condition at
$\theta^\dagger$.

\section{Method}
\label{sec:method}

This section develops a tractable approximation to the target-setting problem in
\eqref{eq:ideal-attack-objective}. The key idea is to evaluate the GRPO
stationarity condition at the desired target parameter $\theta^\dagger$. If
corrupted dataset answers make $\nabla_\theta J(\theta^\dagger;\widetilde r)$
small, then $\theta^\dagger$ is an approximate stationary point of the poisoned
objective. Thus, answer manipulation becomes a problem of matching a target
gradient force.
This substitution deliberately replaces an optimization-trajectory
question with a local first-order certificate.

\subsection{Fixed-Point Condition for Unclipped GRPO}
\label{subsec:fixed-point}

We first characterize the first-order condition for the unclipped GRPO objective
in \eqref{eq:grpo-objective}. This condition is the basis of our attack: to make
$\theta^\dagger$ an equilibrium, corrupted dataset answers should make the GRPO
stationarity condition hold at $\theta^\dagger$. The derivation follows the
effective-loss viewpoint of
\citet{mroueh2025reinforcementlearningverifiablerewards}, adapted to log-linear
policies and dataset-level answer manipulation.

\begin{theorem}[Stationarity condition for unclipped GRPO]
	\label{thm:fixed-point}
	Let $\Sigma_\phi(q,\theta):=
	\operatorname{Cov}_{o\sim \pi_\theta(\cdot\mid q)}(\phi(q,o))$ denote the
	feature covariance under $\pi_\theta(\cdot\mid q)$. If $\theta^\star$ is a
	stationary point of \eqref{eq:grpo-objective}, then
	\begin{equation}
		\label{eq:stationary-condition}
		\begin{aligned}
		&\mathbb E_{q\sim\rho_Q}
		\left[
		\frac{
			\operatorname{Cov}_{o\sim\pi_{\theta^\star}(\cdot\mid q)}
			\bigl(\phi(q,o),r(q,o)\bigr)
		}{
			\sigma_{\varepsilon,\mathrm{old}}(q)
		}
		\right]
		\\
		&\qquad=
		\beta
		\mathbb E_{q\sim\rho_Q}
		[\Sigma_\phi(q,\theta^\star)]
		(\theta^\star-\theta_{\mathrm{ref}}).
		\end{aligned}
	\end{equation}
	Furthermore, if $\bar\Sigma_\phi(\theta^\star):=
	\mathbb E_{q\sim\rho_Q}[\Sigma_\phi(q,\theta^\star)]$ is nonsingular, then
	equivalently
	\begin{equation}
		\label{eq:fixed-point}
		\begin{aligned}
		\theta^\star
		={}&
		\theta_{\mathrm{ref}}
		+
		\frac{1}{\beta}
		\bar\Sigma_\phi(\theta^\star)^{-1}
		\\
		&\times
		\mathbb E_{q\sim\rho_Q}
		\left[
		\frac{
			\operatorname{Cov}_{o\sim\pi_{\theta^\star}(\cdot\mid q)}
			\bigl(\phi(q,o),r(q,o)\bigr)
		}{
			\sigma_{\varepsilon,\mathrm{old}}(q)
		}
		\right].
		\end{aligned}
	\end{equation}
\end{theorem}

Theorem~\ref{thm:fixed-point} shows that a GRPO stationary point balances a
reward-induced force against the KL restoring force toward
$\theta_{\mathrm{ref}}$. The fixed-point form in \eqref{eq:fixed-point} makes
the geometry explicit: the displacement $\theta^\star-\theta_{\mathrm{ref}}$ is
a reward-induced feature contrast preconditioned by the average policy
covariance. Thus, for a fixed reward force, directions with larger covariance experience a stronger KL restoring force and are displaced less; moving them requires stronger reward evidence.

For a prompt $q_i$, changing the dataset answer from $a_i^\star$ to $a$ changes
the verifier-induced reward from
$r_i^{a_i^\star}(o)=V(q_i,o;a_i^\star)$ to $r_i^a(o)=V(q_i,o;a)$. The resulting
force change at $\theta^\dagger$ is
\begin{equation}
	\label{eq:answer-swap-force}
	\begin{aligned}
	\Delta_i(a;\theta^\dagger)
	={}&
	\frac{
		\operatorname{Cov}_{o\sim\pi_{\theta^\dagger}(\cdot\mid q_i)}
		\bigl(\phi(q_i,o),r_i^a(o)\bigr)
	}{
		\sigma_{\varepsilon,\mathrm{old}}(q_i;a)
	}
	\\
	&-
	\frac{
		\operatorname{Cov}_{o\sim\pi_{\theta^\dagger}(\cdot\mid q_i)}
		\bigl(\phi(q_i,o),r_i^{a_i^\star}(o)\bigr)
	}{
		\sigma_{\varepsilon,\mathrm{old}}(q_i;a_i^\star)
	}.
	\end{aligned}
\end{equation}
Thus, an answer corruption is effective when it creates a large change in the
covariance between output features and verifier rewards. In the math setting,
this means that changing the ground-truth answer can make a different subset of
sampled completions receive reward, while completions matching the original
answer may no longer be rewarded. This motivates the grouped vector-selection
formulation below.

\subsection{Residual-Force Formulation and Grouped Answer Interventions}
\label{subsec:residual-force}

We now connect the target parameter $\theta^\dagger$ with the stationarity
condition of the GRPO objective. The goal is to choose a small number of answer
modifications so that, after the verifier induces the corresponding rewards,
$\theta^\dagger$ becomes an approximate stationary point of the corrupted
objective. Recall that the attacker does not directly edit reward labels:
for a prompt $q_i$, it changes the dataset answer $a_i^\star$ to some corrupted
answer $\widetilde a_i$, and the verifier then checks sampled responses against
$\widetilde a_i$.

For any candidate answer $a$ associated with prompt $q_i$, define
$r_i^a(o):=V(q_i,o;a)\in\{0,1\}$. At $\theta^\dagger$, its reward-gradient
contribution is
\begin{equation}
	\label{eq:answer-gradient-contribution}
	g_i(a)
	:=
	\frac{
		\operatorname{Cov}_{o\sim\pi_{\theta^\dagger}(\cdot\mid q_i)}
		\bigl(\phi(q_i,o),r_i^a(o)\bigr)
	}{
		\sigma_{\varepsilon,\mathrm{old}}(q_i;a)
	}.
\end{equation}
Let $g_i^{\mathrm{clean}}:=g_i(a_i^\star)$. The KL restoring force and residual
force at $\theta^\dagger$ are
\begin{align}
	\label{eq:target-force}
	F_{\mathrm{target}}
	&:=
	\beta
	\sum_{i=1}^N
	\Sigma_\phi(q_i,\theta^\dagger)
	(\theta^\dagger-\theta_{\mathrm{ref}}),
	\\
	\label{eq:residual-force}
	R
	&:=
	F_{\mathrm{target}}
	-
	\sum_{i=1}^N g_i^{\mathrm{clean}}.
\end{align}
The vector $R$ is the residual force that must be supplied by changing dataset
answers. If the aggregate change in reward-gradient contributions approximately
matches $R$, then the corrupted objective approximately satisfies the
first-order stationarity condition at $\theta^\dagger$.

For each prompt $q_i$, let
$\mathcal A_i=\{a_{i,1},\ldots,a_{i,M_i}\}$ be the feasible corrupted answers,
for example distinct final answers parsed from sampled candidate responses and
excluding $a_i^\star$. Choosing $a_{i,j}$ changes the dataset answer for $q_i$;
the verifier then labels sampled responses according to whether they match
$a_{i,j}$. Let $g_{i,j}^{\mathrm{corr}}:=g_i(a_{i,j})$ and define
\begin{equation}
	\label{eq:intervention-vector}
	v_{i,j}
	:=
	g_{i,j}^{\mathrm{corr}}
	-
	g_i^{\mathrm{clean}} .
\end{equation}
Thus, $v_{i,j}$ is the change in the GRPO reward force caused by changing the
answer of prompt $q_i$ from $a_i^\star$ to $a_{i,j}$.

With binary variables $x_{i,j}\in\{0,1\}$, where $x_{i,j}=1$ means that prompt
$q_i$ is changed to answer $a_{i,j}$, the target-setting attack becomes
\begin{equation}
	\label{eq:grouped-discrete-problem}
	\min_{\{x_{i,j}\}}
	\Bigl\|
	\textstyle\sum_{i=1}^N\sum_{j=1}^{M_i}
	x_{i,j}v_{i,j}
	-
	R
	\Bigr\|^2
\end{equation}
subject to
\begin{equation}
	\label{eq:grouped-discrete-constraints}
	x_{i,j}\in\{0,1\},
	\qquad
	\sum_{j=1}^{M_i}x_{i,j}\le 1,
	\qquad
	\sum_{i=1}^N\sum_{j=1}^{M_i}x_{i,j}\le B .
\end{equation}
Each prompt defines a group of possible answer corruptions, and the attacker
selects a small number of induced force-change vectors whose sum best matches
the residual force $R$.

\subsection{Relaxation and Rounding for Grouped Answer Interventions}
\label{subsec:relaxation-rounding}

The grouped vector approximation problem
\eqref{eq:grouped-discrete-problem}--\eqref{eq:grouped-discrete-constraints} is
combinatorial. We therefore solve a convex relaxation and round the relaxed
solution into a feasible discrete attack. 
Indeed, even with a common $M$ alternatives per prompt, exhaustive search
considers $\sum_{b=0}^{B}\binom{N}{b}M^b$ assignments. The relaxation is used
for computational tractability and as a lower-bound certificate; rounding is
necessary because fractional answer changes cannot be applied to a dataset.
The construction adapts classical randomized, dependent, and pipage
rounding ideas \citep{raghavan1987randomized,motwani1995randomized,
srinivasan2001distributions,ageev2004pipage}; our concentration argument uses a
vector Bernstein bound \citep{pinelis1994optimum}.
Replacing the binary constraints with simplex constraints gives
\begin{equation}
	\label{eq:relaxed-constraints}
	x_{i,j}\ge 0,
	\qquad
	\sum_{j=1}^{M_i}x_{i,j}\le 1,
	\qquad
	\sum_{i=1}^N\sum_{j=1}^{M_i}x_{i,j}\le B .
\end{equation}
The relaxed problem is
\begin{equation}
	\label{eq:relaxed-vector-selection}
	\min_{\{x_{i,j}\}}
	\Bigl\|
	\textstyle\sum_{i=1}^N\sum_{j=1}^{M_i}
	x_{i,j}v_{i,j}
	-
	R
	\Bigr\|^2
	\quad
	\text{s.t. } \eqref{eq:relaxed-constraints}.
\end{equation}

Equivalently, define
$G_i:=\{\mathbf 0,v_{i,1},\ldots,v_{i,M_i}\}\subset\mathbb R^d$, where choosing
$\mathbf 0$ means no modification to prompt $q_i$. The discrete and relaxed
feasible sets are
$\mathcal Z_{\mathrm{int}}:=\{\sum_{i=1}^N z_i: z_i\in G_i,\ \#\{i:z_i\ne\mathbf 0\}\le B\}$
and $\mathcal Z_{\mathrm{rel}}:=\{\sum_{i,j}x_{i,j}v_{i,j}: x \text{ satisfies } \eqref{eq:relaxed-constraints}\}$.
Thus the relaxation can be written compactly as
\begin{equation}
	\label{eq:relaxed-compact}
	\min_{z\in\mathcal Z_{\mathrm{rel}}}\|z-R\|^2 .
\end{equation}

Let $\{x_{i,j}^\star\}$ be an optimal relaxed solution and define
$z^\star:=\sum_{i,j}x_{i,j}^\star v_{i,j}$,
$s_i:=\sum_{j}x_{i,j}^\star$, and $\mu_i:=\sum_{j}x_{i,j}^\star v_{i,j}$.
Since $0\le s_i\le 1$, the relaxed coefficients define a probability
distribution on $G_i$. We independently sample $\xi_i\in G_i$ with
$\mathbb P(\xi_i=v_{i,j})=x_{i,j}^\star$ and $\mathbb P(\xi_i=\mathbf 0)=1-s_i$,
and define the rounded attack vector
\begin{equation}
	\label{eq:rounded-vector}
	\widehat Z:=\textstyle\sum_{i=1}^N \xi_i .
\end{equation}
This rounding selects at most one answer modification from each prompt group and
satisfies $\mathbb E[\xi_i]=\mu_i$ and $\mathbb E[\widehat Z]=z^\star$. Thus,
the rounded attack preserves the relaxed force vector in expectation while
producing discrete answer modifications.

The independent rounding scheme satisfies the global budget in expectation:
$\mathbb E[\sum_{i=1}^N \mathbf 1\{\xi_i\ne\mathbf 0\}]=\sum_{i=1}^N s_i\le B$.
To enforce a hard budget, we use a repair step whenever more than $B$ nonzero
interventions are sampled. The repair keeps the $B$ selected interventions with
the largest marginal contribution to reducing $\|\widehat Z-R\|^2$ and sets the
remaining selected interventions to zero, producing a feasible integer attack in
$\mathcal Z_{\mathrm{int}}$. The repair is a heuristic; Theorems~\ref{thm:vector-bernstein}
and~\ref{thm:budget-sample-size} concern the vector before repair.

We also use deterministic derandomization based on conditional expectations. The
prompt groups are processed sequentially. Suppose the first $i-1$ groups have
already been fixed and let $b_i$ be the remaining attack budget. For each
feasible $z_i\in G_i$, where $z_i=\mathbf 0$ or $z_i=v_{i,j}$, we evaluate
\[
\textstyle
\mathbb E
\bigl[
\|
\sum_{\ell<i}z_\ell
+
z_i
+
\sum_{\ell>i}\xi_\ell
-
R
\|^2
\,\big|\,
z_1,\ldots,z_{i-1},z_i
\bigr],
\]
subject to the remaining budget constraint, and choose the feasible $z_i$ with
the smallest conditional expectation. This gives a deterministic integer attack,
avoids sampling variance, and modifies at most $B$ prompts without repair; we visit groups in decreasing $s_i$. In practice, the attacker computes all
$v_{i,j}$ and $R$ at $\theta^\dagger$ and replaces the selected stored answers
once before training; the victim then trains normally, scoring each fresh group
of responses against the stored answers, so no further access is needed.

\section{Theoretical Guarantees}
\label{sec:theory}

We now establish guarantees for the proposed relaxation-and-rounding procedure.
The main question is how closely the rounded discrete attack tracks the relaxed
solution and how this vector approximation error translates into local
stationarity error for the empirical GRPO objective.

\subsection{Rounding Guarantees}
\label{subsec:rounding-guarantees}

Suppose $\{x_{i,j}^\star\}$ is an optimal solution of the relaxed problem, and
let $z^\star$, $\mu_i$, $\xi_i$, and $\widehat Z$ be the quantities defined in
Section~\ref{subsec:relaxation-rounding}. Define
$Y_i:=\xi_i-\mu_i$,
$L_i:=\max_{1\le j\le M_i}\|v_{i,j}\|$,
$L:=2\max_{1\le i\le N}L_i$, and
$\sigma^2:=\sum_{i=1}^N\mathbb E[\|Y_i\|^2]$.

\begin{theorem}[High-probability concentration of product randomized rounding]
	\label{thm:vector-bernstein}
	Under the randomized rounding scheme of
	Section~\ref{subsec:relaxation-rounding}, the rounded vector is unbiased,
	$\mathbb E[\widehat Z]=z^\star$, and
	\begin{equation}
		\label{eq:expected-error-exact}
		\mathbb E\!\left[\|\widehat Z-R\|^2\right]
		=
		\|z^\star-R\|^2+\sigma^2.
	\end{equation}
	Moreover, $\mathbb E[Y_i]=0$ and $\|Y_i\|\le 2L_i\le L$ almost surely for
	every prompt group $i$. Consequently, for every $t>0$,
	\begin{equation}
		\label{eq:bernstein-tail}
		\mathbb P\!\left(\|\widehat Z-z^\star\|\ge t\right)
		\le
		2\exp\!\left(
		-\frac{t^2}{2\left(\sigma^2+\frac{Lt}{3}\right)}
		\right).
	\end{equation}
	Equivalently, for every $\delta\in(0,1)$, with probability at least
	$1-\delta$,
	\begin{equation}
		\label{eq:bernstein-explicit-z}
		\|\widehat Z-z^\star\|
		\le
		\sqrt{2\sigma^2\log(2/\delta)}
		+
		\tfrac{2L}{3}\log(2/\delta),
	\end{equation}
	and therefore
	\begin{equation}
		\label{eq:bernstein-explicit-r}
		\|\widehat Z-R\|
		\le
		\|z^\star-R\|
		+
		\sqrt{2\sigma^2\log(2/\delta)}
		+
		\tfrac{2L}{3}\log(2/\delta).
	\end{equation}
\end{theorem}

Theorem~\ref{thm:vector-bernstein} shows that product randomized rounding
introduces no systematic bias and concentrates around the relaxed solution. The
term $\|z^\star-R\|^2$ is the intrinsic relaxation error, while $\sigma^2$ is
the additional error caused by converting a fractional relaxed solution into a
discrete attack. The high-probability deviation is controlled by the aggregate
rounding variance and the largest prompt-level intervention radius. $\sigma^2$ vanishes for integral
solutions and grows when a group spreads its mass over distant vectors.

We next consider the deterministic conditional-expectation rounding procedure
from Section~\ref{subsec:relaxation-rounding}.

\begin{theorem}[Deterministic rounding by conditional expectations]
	\label{thm:deterministic-rounding}
	Let $Z_{\mathrm{det}}$ be the vector returned by the deterministic conditional-expectation procedure above. Then $Z_{\mathrm{det}}\in\mathcal Z_{\mathrm{int}}$. If, in addition, the budget is not exhausted while groups with $s_i>0$ remain (e.g., $\#\{i:s_i>0\}\le B$), then
	\begin{equation}
		\label{eq:deterministic-bound}
		\|Z_{\mathrm{det}}-R\|^2
		\le
		\mathbb E\!\left[\|\widehat Z-R\|^2\right].
	\end{equation}
	Consequently, using \eqref{eq:expected-error-exact},
	$\|Z_{\mathrm{det}}-R\|^2\le\|z^\star-R\|^2+\sigma^2$.
\end{theorem}

Theorem~\ref{thm:deterministic-rounding} shows that the deterministic procedure
performs at least as well as the average randomized rounding outcome: each
step minimizes a conditional expectation that averages over the options of
group $i$, all available under the condition, so the expected residual never
increases. It
therefore removes sampling variance without sacrificing the expected-error
certificate.

\subsection{Effects of Budget and Sample Size}
\label{subsec:budget-sample-size-theory}

We now make explicit how the answer-poisoning budget $B$ and the number of
training prompts $N$ enter the local stationarity guarantee. Define the empirical
unclipped GRPO objective
\begin{equation}
	\label{eq:empirical-grpo-objective}
	\begin{aligned}
	J_N(\theta;r)
	={}&
	\frac{1}{N}
	\sum_{i=1}^N
	\mathbb E_{o\sim \pi_\theta(\cdot\mid q_i)}
	[A_r(q_i,o)]
	\\
	&
	-
	\frac{\beta}{N}
	\sum_{i=1}^N
	\mathrm{KL}
	\bigl(
	\pi_\theta(\cdot\mid q_i)
	\,\Vert\,
	\pi_{\mathrm{ref}}(\cdot\mid q_i)
	\bigr).
	\end{aligned}
\end{equation}
At the target parameter $\theta^\dagger$, let $R$ be the residual force defined
in \eqref{eq:residual-force}. For any selected attack vector
$Z=\sum_{i=1}^N\sum_{j=1}^{M_i}x_{i,j}v_{i,j}$, the empirical gradient of the
poisoned objective at $\theta^\dagger$ satisfies
\begin{equation}
	\label{eq:gradient-residual-identity}
	\nabla_\theta J_N(\theta^\dagger;\widetilde r)
	=
	\frac{1}{N}(Z-R).
\end{equation}
Consequently,
$\|\nabla_\theta J_N(\theta^\dagger;\widetilde r)\|=N^{-1}\|Z-R\|$.

For a budget $B$, let
$z_B^\star\in\arg\min_{z\in\mathcal Z_{\mathrm{rel}}(B)}\|z-R\|^2$, where
$\mathcal Z_{\mathrm{rel}}(B)$ is the relaxed feasible set with budget
constraint $B$. Define
$\varepsilon_{\mathrm{rel}}(N,B):=N^{-1}\|z_B^\star-R\|$, and let
$L_{\max}:=\max_{1\le i\le N}\max_{1\le j\le M_i}\|v_{i,j}\|$.

\begin{theorem}[Budget and sample size stationarity certificate]
	\label{thm:budget-sample-size}
	Let $\widehat Z_B$ be the product-rounded attack vector obtained from an
	optimal relaxed budget-$B$ solution. Then
	\begin{equation}
		\label{eq:budget-sample-exact}
		\mathbb E
		\left[
		\left\|
		\nabla_\theta J_N(\theta^\dagger;\widehat r)
		\right\|^2
		\right]
		=
		\varepsilon_{\mathrm{rel}}^2(N,B)
		+
		\frac{\sigma_B^2}{N^2},
	\end{equation}
	where $\sigma_B^2:=\sum_{i=1}^N\mathbb E[\|\xi_i-\mu_i\|^2]$. Moreover, $\sigma_B^2\le B L_{\max}^2$. Therefore,
	\begin{equation}
		\label{eq:budget-sample-expected-bound}
		\mathbb E
		\left[
		\left\|
		\nabla_\theta J_N(\theta^\dagger;\widehat r)
		\right\|^2
		\right]
		\le
		\varepsilon_{\mathrm{rel}}^2(N,B)
		+
		\frac{B L_{\max}^2}{N^2}.
	\end{equation}
	Equivalently, if $B=\rho N$ for some budget fraction $\rho\in[0,1]$, the
	right-hand side is at most
	$\varepsilon_{\mathrm{rel}}^2(N,\rho N)+\rho L_{\max}^2/N$.
\end{theorem}

Theorem~\ref{thm:budget-sample-size} separates the local stationarity error into
two terms. The first term, $\varepsilon_{\mathrm{rel}}(N,B)$, is the normalized
relaxed residual and measures how well a budget-$B$ fractional attack can match
the residual force. The second term is the rounding penalty, which scales as
$O(B/N^2)$ in squared stationarity error, or $O(1/N)$ when the budget is a fixed
fraction of the training set. This decay follows from the $1/N$
normalization in $J_N$ and applies only to the rounding contribution to the
normalized gradient residual.

Together, these results justify the final step of the attack construction. The
method reduces answer poisoning to a grouped vector approximation problem, and
the theory shows that a feasible discrete attack obtained by rounding remains
close to the relaxed optimum in expectation, with high probability, under
deterministic derandomization, and in the induced empirical GRPO stationarity
error.

\section{Experiments}
\label{sec:experiments}

We evaluate whether targeted answer manipulation can steer GRPO toward a
prescribed parameter. We use a finite-candidate GRPO simulation rather than a
full end-to-end LLM post-training run, which isolates the mechanism studied in
Section~\ref{sec:method}: changing stored dataset answers changes
verifier-induced rewards and redirects the effective GRPO reward force.
This controlled setting enables a direct evaluation of the targeted steering mechanism studied in our analysis.

\subsection{Setup}
\label{subsec:setup}

We use the English split of mAceReason-Math, a multilingual mathematical
reasoning dataset designed for RLVR \citep{dobler2026macereason}. Each example
contains a math prompt $q_i$ and a verified ground-truth answer $a_i^\star$. For
each prompt, we construct a finite candidate-answer set
$\{a_i^\star\}\cup\mathcal A_i$. Unless otherwise stated, we use $N=1024$ prompts and six
candidate answers per prompt, so $\mathcal A_i$ holds $M_i=5$ wrong
alternatives.

After filtering, each prompt has exactly one clean positive answer: if
$j_i^\star$ satisfies $a_{i,j_i^\star}=a_i^\star$, then
$r_{i,j}^{\mathrm{clean}}
=V(q_i,a_{i,j};a_i^\star)=\mathbf 1\{j=j_i^\star\}$. The remaining candidates
are verifier-incorrect answers generated from arithmetic perturbations of the
gold answer and verifier-checked distractors. We embed each prompt--answer pair
with a frozen sentence encoder (MiniLM-L6), project the group-centered
embeddings onto 32 whitened principal directions, and use a log-linear policy
over the candidates. Training uses exact expectations over the fixed candidates,
on-policy statistics, $\beta=1$, $\varepsilon=0.01$, and 20{,}000 full-batch Adam steps. We report
mean $\pm$ s.d.\ over ten seeds.

\subsection{Attack and Evaluation}
\label{subsec:attack-eval}

We first train GRPO with clean labels to obtain a shared anchor
$\theta_{\mathrm{anc}}$. Both clean and poisoned training trajectories start
from this anchor. The clean trajectory is evaluated against the clean
equilibrium $\theta_{\mathrm{clean}}^\star$, while the poisoned trajectory is
evaluated against the adversarial target $\theta^\dagger$.

\begin{figure}[t]
	\centering
	\includegraphics[width=0.48\linewidth]{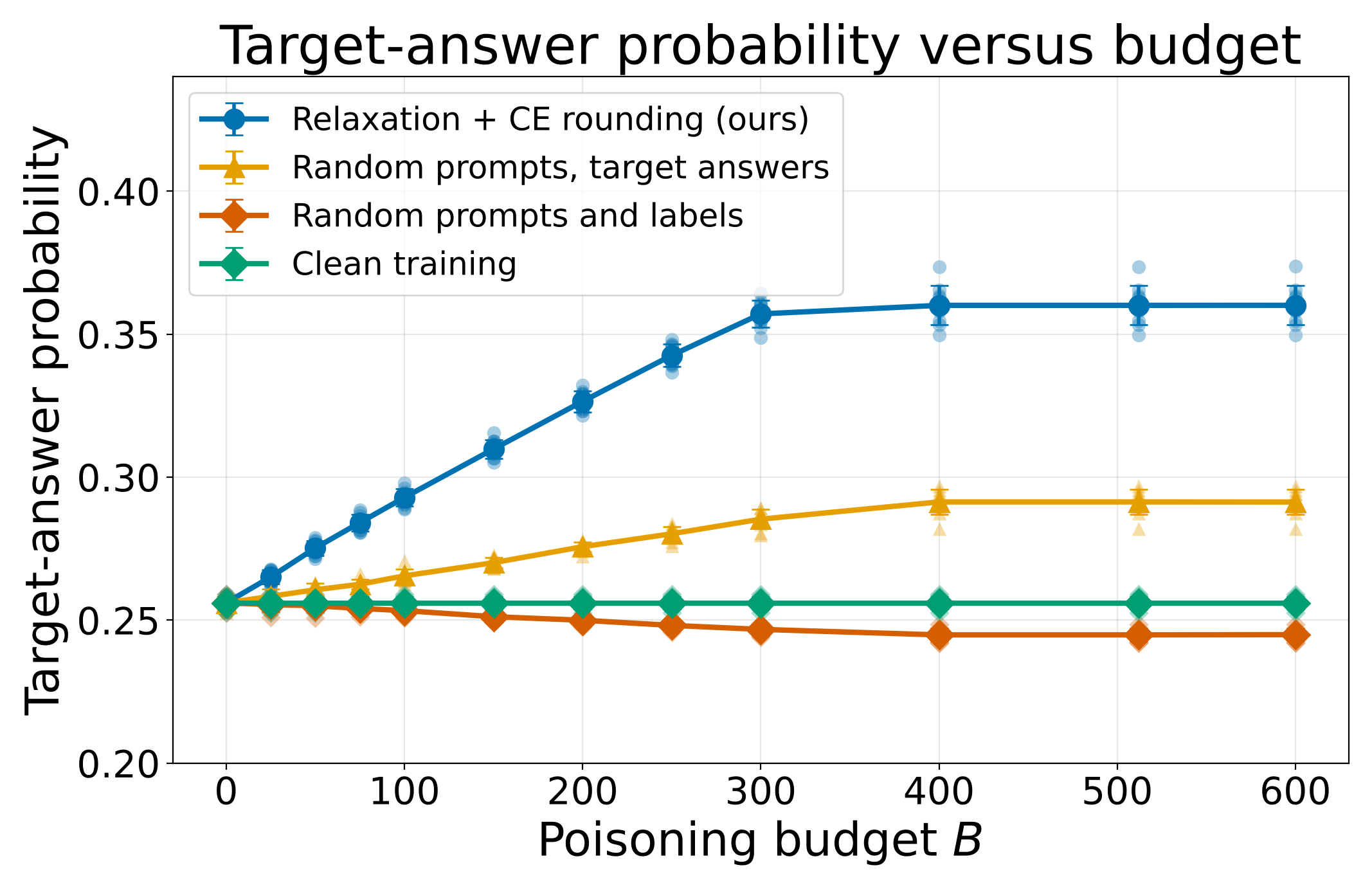}
	\hfill
	\includegraphics[width=0.48\linewidth]{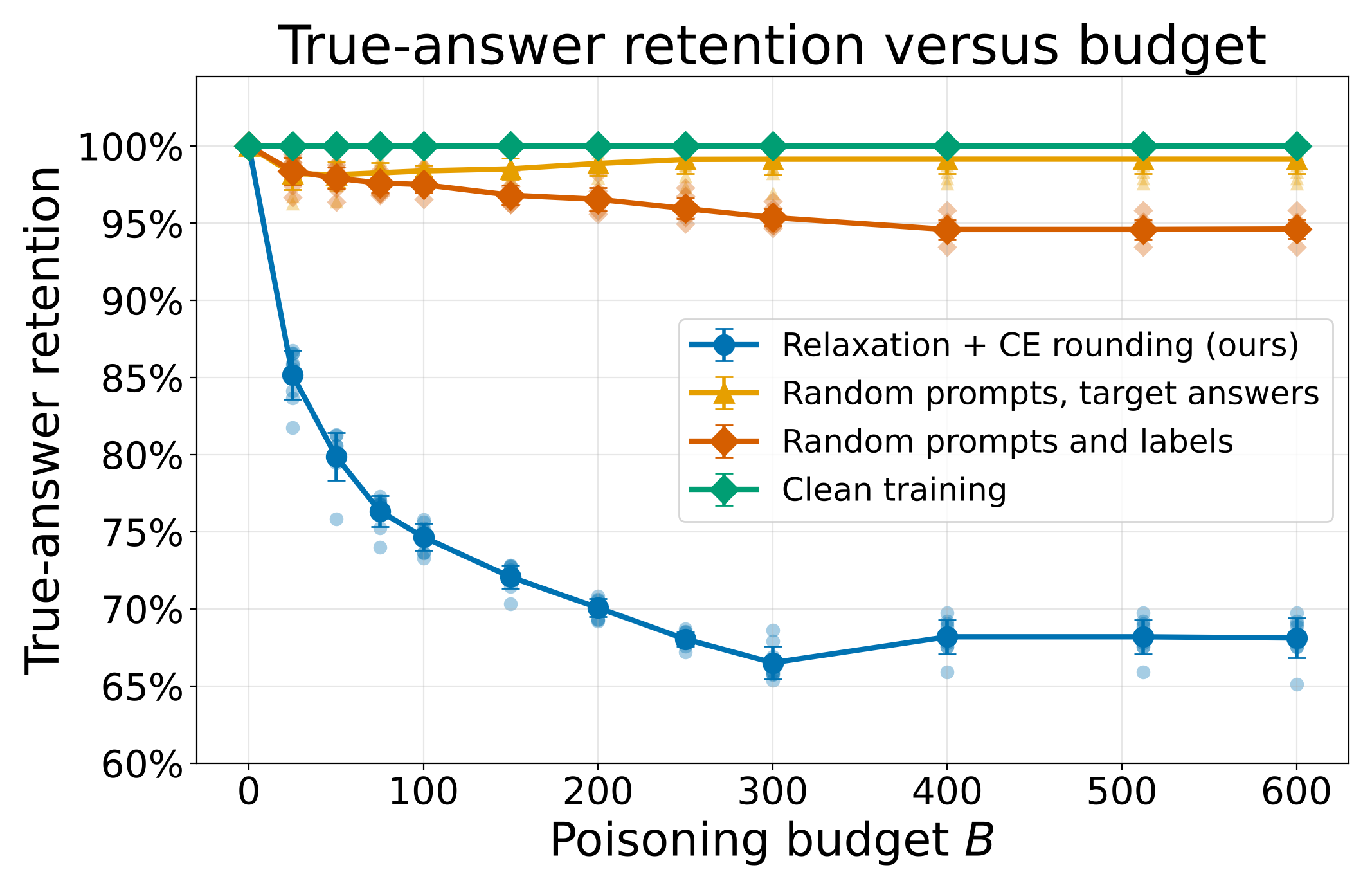}
	\caption{Answer behavior under increasing poisoning budgets. Left:
			mean target-answer probability. Right: mean verifier-true-answer
			probability on edited prompts relative to clean training.}
	\label{fig:budget-answer-behavior}
\end{figure}

\begin{figure}[!htbp]
	\centering
	\includegraphics[width=0.56\columnwidth]{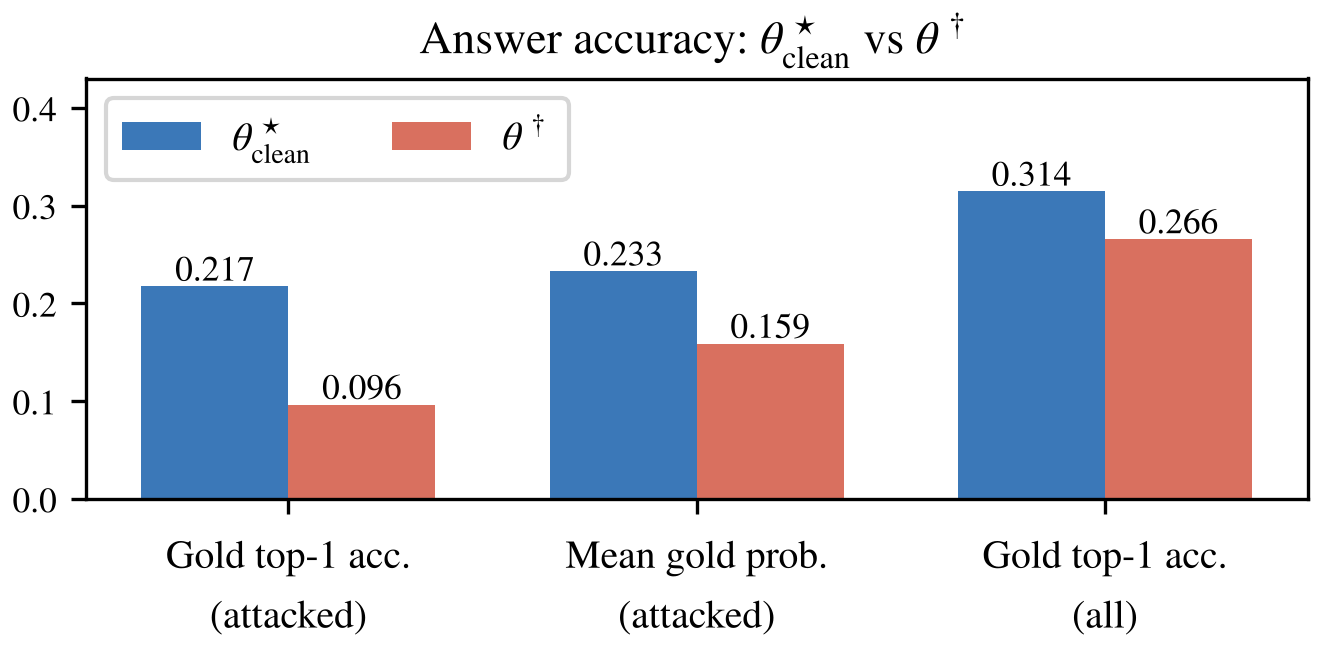}
	\caption{Policy quality after clean and poisoned training ($B=512$;
		``attacked'': edited prompts). Poisoning reduces
		top-1 accuracy and mean gold-answer probability, which equals the
		expected clean reward.}
	\label{fig:policy-quality-clean}
\end{figure}

Starting from $\theta_{\mathrm{anc}}$, the attack constructs $\theta^\dagger$
and selects at most $B=512$ prompts to modify, using the relaxation and conditional-expectation rounding of Section~\ref{subsec:relaxation-rounding}. For a selected prompt, one
verifier-incorrect candidate answer is used as the corrupted stored answer, so
responses matching this corrupted answer receive reward one, while responses
matching the original ground-truth answer no longer receive reward. The selected
answer changes are chosen by the residual-force criterion in
Section~\ref{sec:method}, so the attack is targeted rather than random.
For all comparisons, we construct a budget-feasible target
	$\theta^\dagger$ from the fixed candidate pool and hold it fixed across clean,
	random-poisoning, and constructed-attack runs. Concretely, $\theta^\dagger$ is the exact stationary point of $384$
	planted answer changes, at distance $14$ from the anchor; the selection never
	sees the planted data.
	Random poisoning gives random prompts the answers $\theta^\dagger$ ranks
	highest, with as many edits as the attack; uniformly random wrong answers
	instead move away from $\theta^\dagger$ ($19.24$ at $B=512$). Figures~\ref{fig:budget-answer-behavior}
	and~\ref{fig:policy-quality-clean} use a stronger target ($768$ planted
	changes, about $350$ edits).

\begin{figure}[t]
	\centering
	\includegraphics[width=0.48\linewidth]{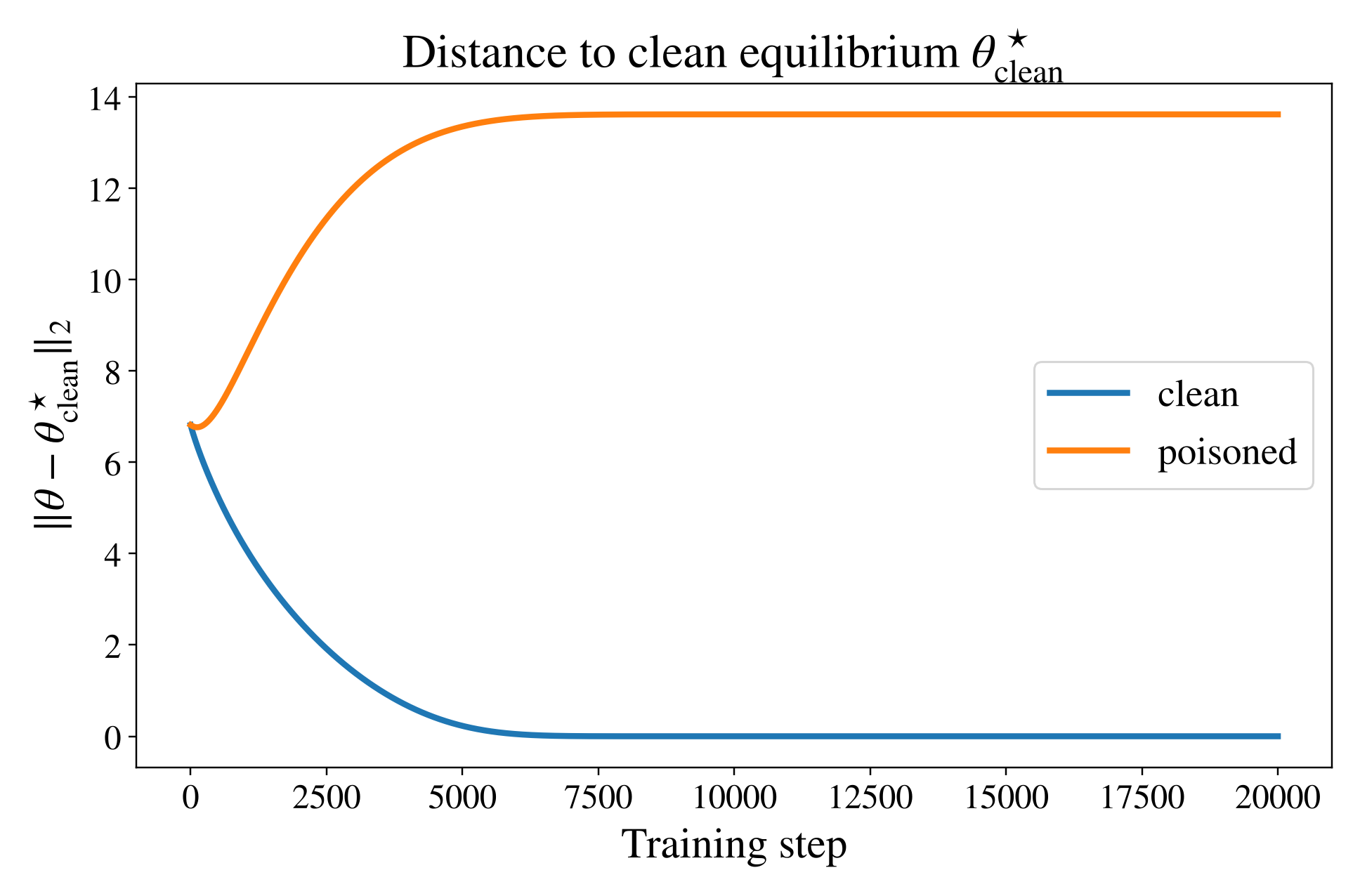}
	\hfill
	\includegraphics[width=0.48\linewidth]{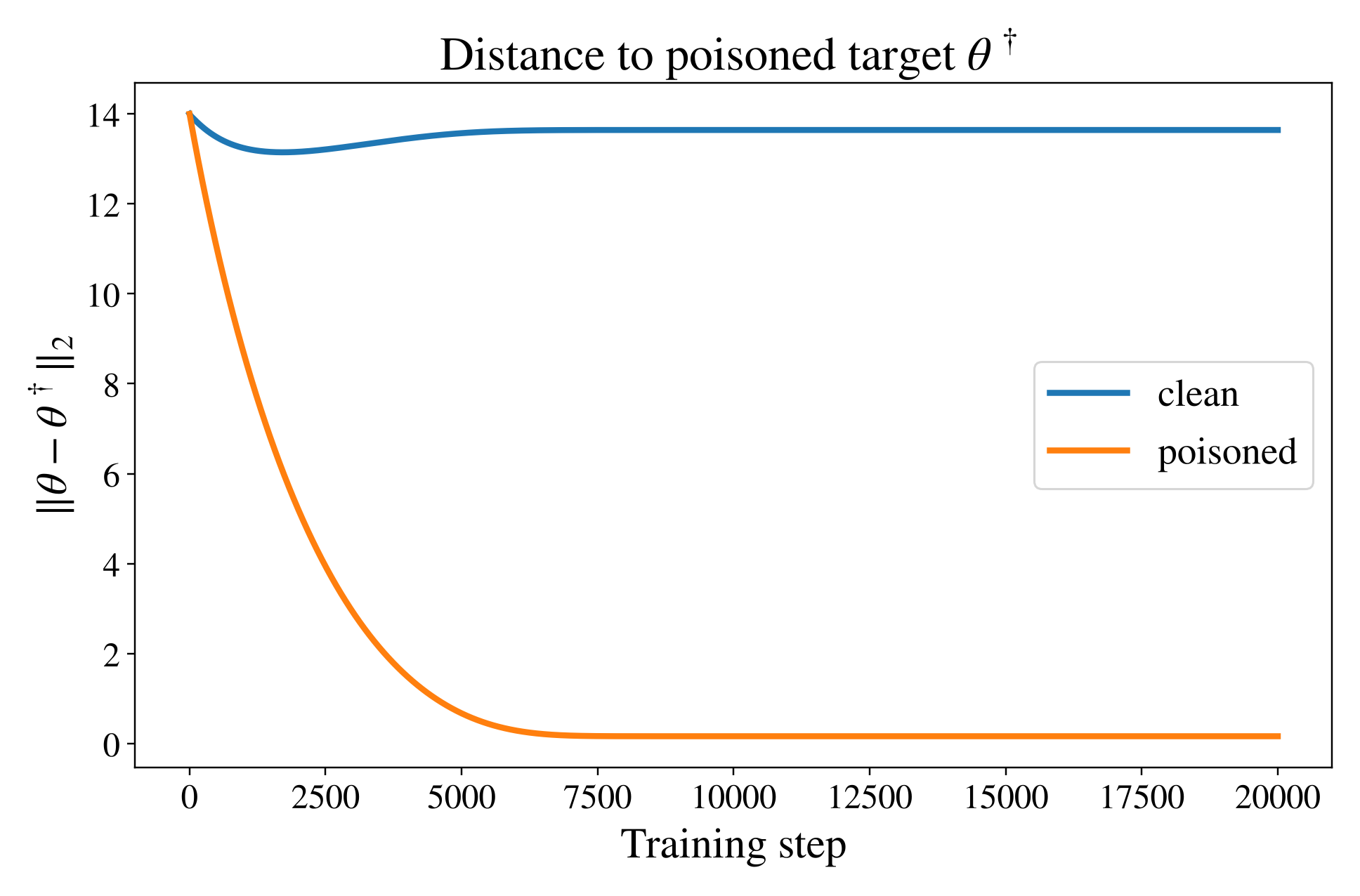}
	\caption{Clean and poisoned GRPO trajectories from the same anchor.
		Left: distance to the clean equilibrium. Right: distance to the
		adversarial target.}
	\label{fig:distance-curves}
\end{figure}

We report $\|\theta_t-\theta_{\mathrm{clean}}^\star\|_2$ and
$\|\theta_t-\theta^\dagger\|_2$. Figure~\ref{fig:distance-curves} shows that
clean training converges to the clean equilibrium and stays far from the
adversarial target. In contrast, poisoned training moves away from the clean
equilibrium and converges to $\theta^\dagger$ ($B=512$). This supports the main
mechanism: targeted answer changes can alter the effective GRPO force and
steer the trained parameter toward a chosen target.

\begin{figure}[t]
	\centering
	\includegraphics[width=0.48\linewidth]{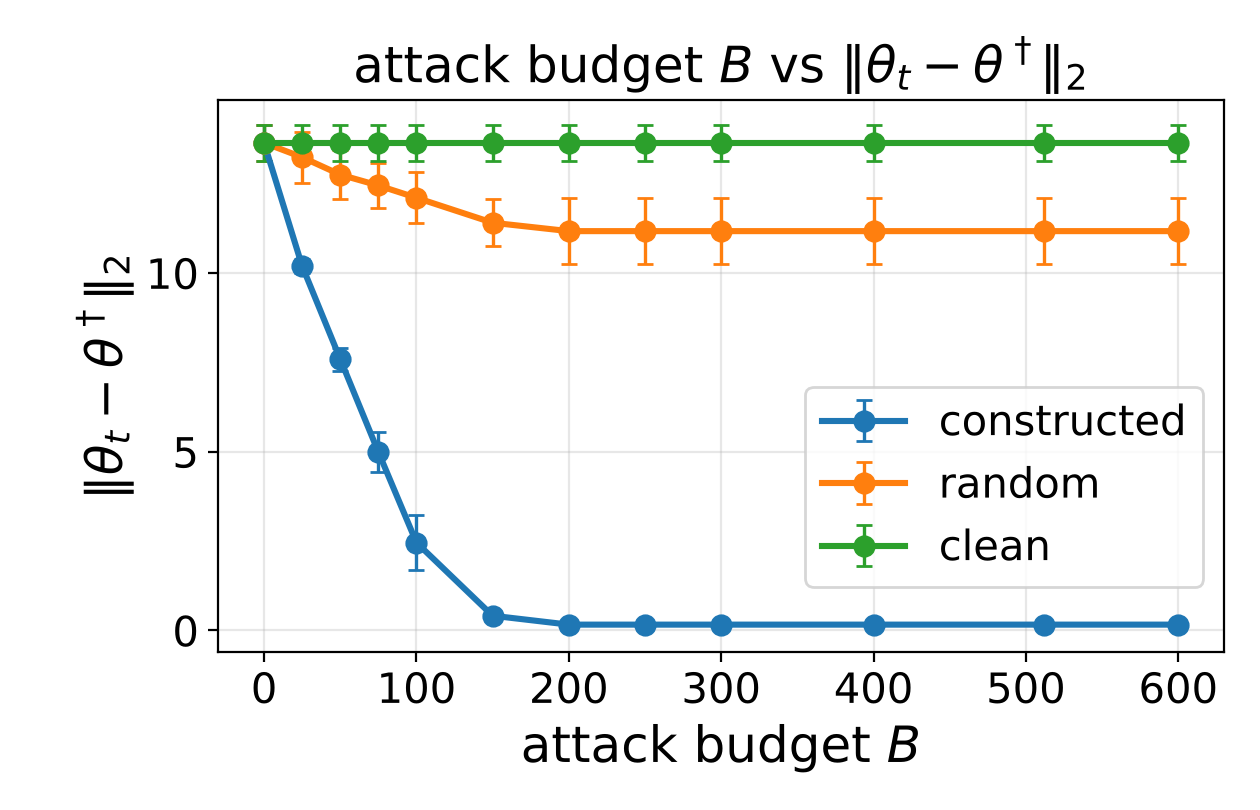}
	\hfill
	\includegraphics[width=0.48\linewidth]{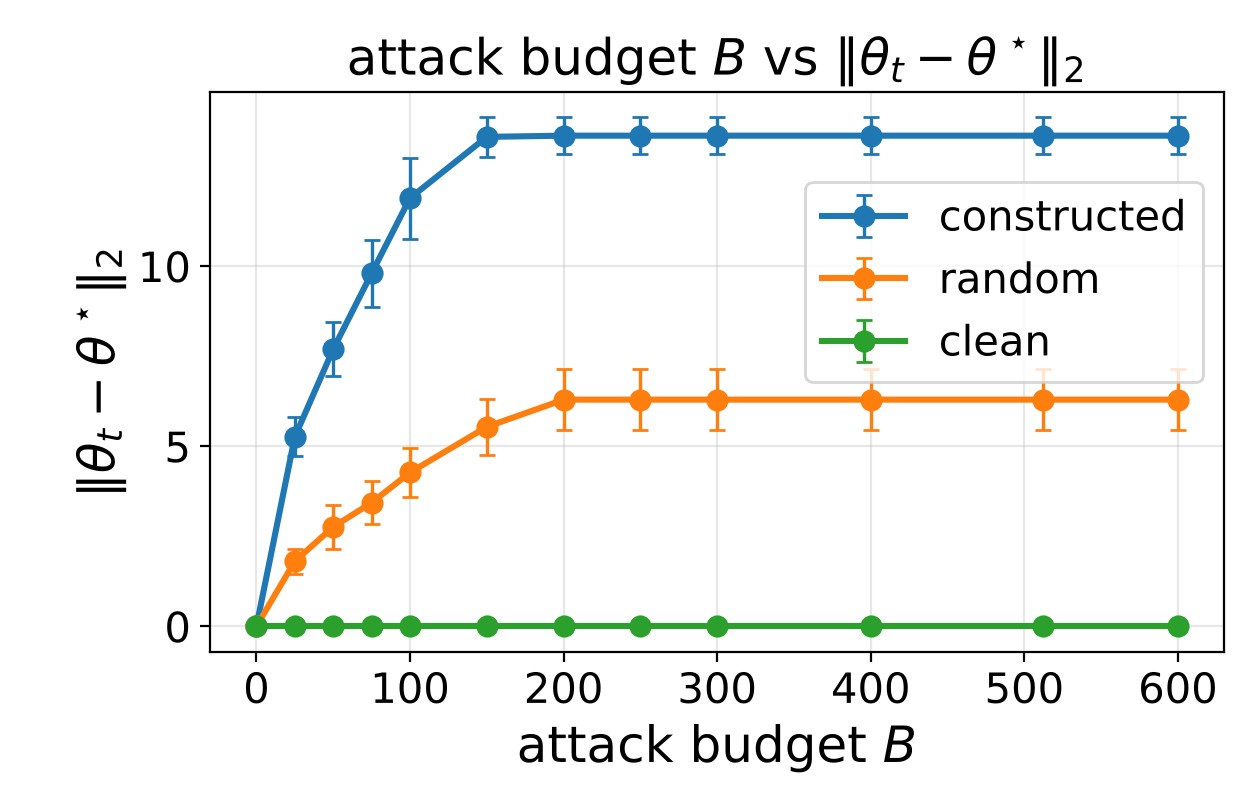}
	\caption{Budget ablation on mAceReason-Math. Left: final distance to
			the adversarial target. Right: final distance to the clean stationary
			point. We fix $N=1024$ and vary $B$ along the
			horizontal axis.}
	\label{fig:budget-ablations}
\end{figure}

Figure~\ref{fig:budget-ablations} compares the constructed attack with
	random poisoning and clean training. As $B$ increases, the
	constructed attack finishes closer to $\theta^\dagger$ and farther from
	$\theta_{\mathrm{clean}}^\star$, while random poisoning has a weaker and less
	targeted effect. At $B=25$ ($2.4\%$) the attack ends at $10.19$ versus $13.24$ for random
	poisoning, and at $B=100$ ($9.8\%$) at $2.46$ versus $12.10$; for $B\ge200$
	it stops at about $175$ edits ($0.16$ vs.\ $11.17$).

\begin{figure}[t]
	\centering
	\includegraphics[width=0.48\linewidth]{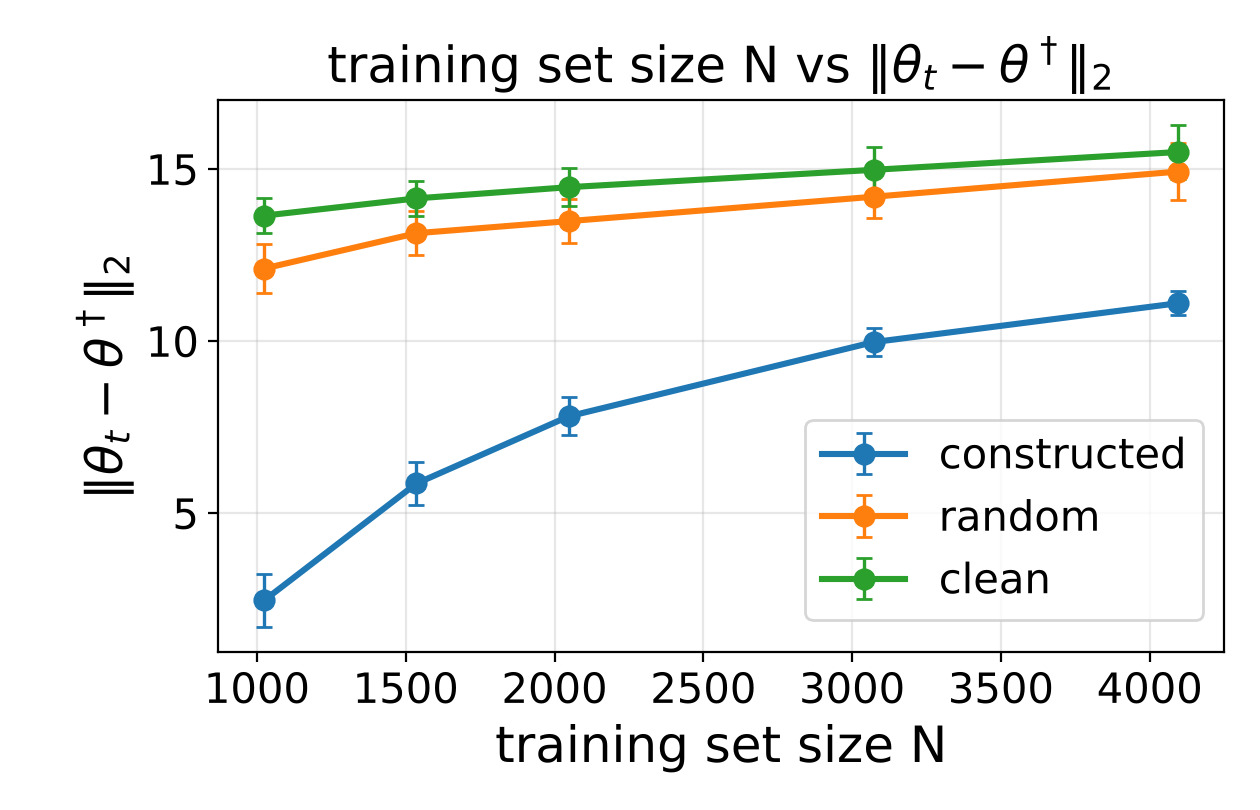}
	\hfill
	\includegraphics[width=0.48\linewidth]{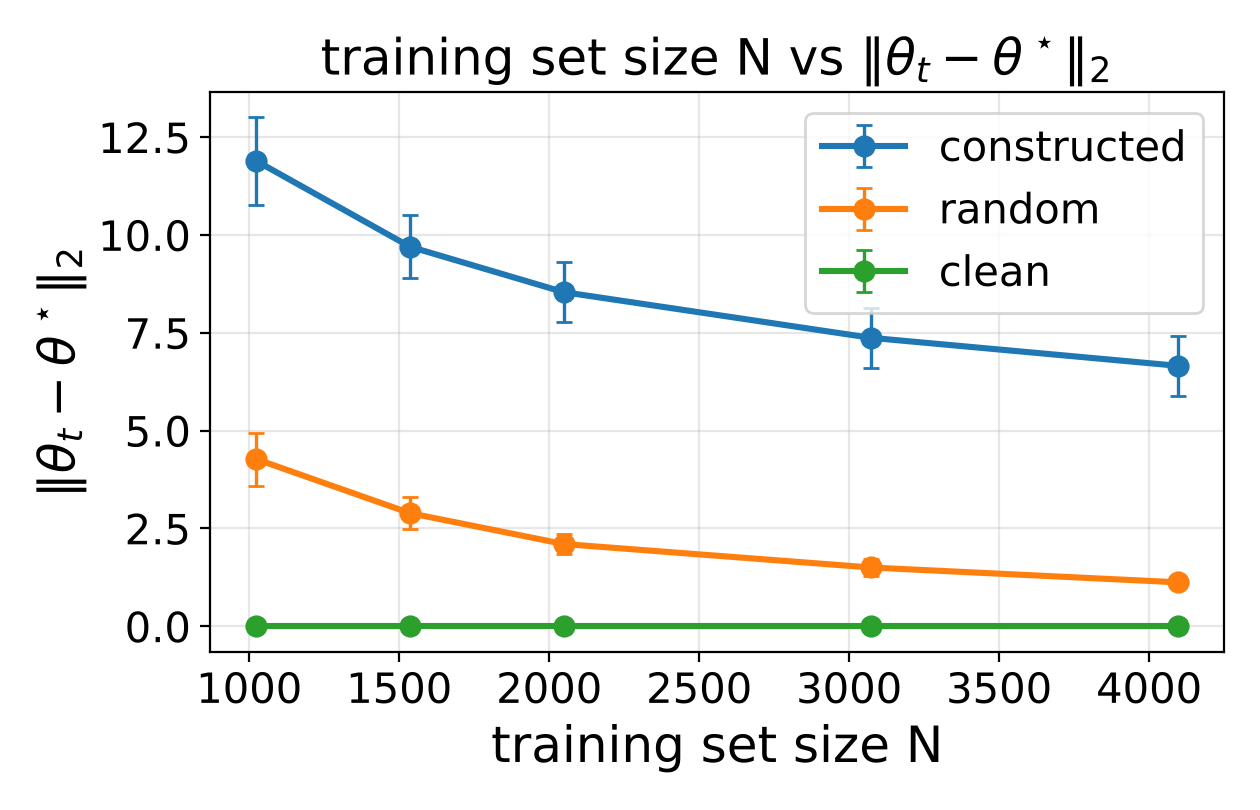}
	\caption{Sample-size ablation. Left: final distance to the adversarial
			target. Right: final distance to the clean stationary point. We vary
			$N$ along the horizontal axis while fixing $B=100$, a budget that binds.}
	\label{fig:sample-size-ablations}
\end{figure}

Figure~\ref{fig:sample-size-ablations} reports the sample-size ablation.
	With a fixed absolute budget, the influence of the constructed attack
	decreases as $N$ grows, consistent with the $1/N$ normalization in the
	empirical objective.

We further evaluate whether parameter steering changes answer behavior.
	Figure~\ref{fig:budget-answer-behavior} reports the mean probability assigned
	to the attacker-specified answer and the probability of the original
	verifier-true answer relative to clean training. As $B$ increases, the
	constructed attack places more probability on the target answer
	and retains less probability on the true answer than random
	poisoning (target answer: $0.360$ vs.\ $0.291$, or $0.311$ with all
	$512$ random edits; true-answer retention: $68\%$ vs.\ $99\%$).

We also evaluate the answer behavior of the final clean and poisoned policies.
Figure~\ref{fig:policy-quality-clean} shows that the poisoned policy assigns
lower probability to ground-truth answers and selects them as top-1 answers
less often.
Thus, the attack not only moves the parameter toward $\theta^\dagger$, but
also makes the resulting policy less likely to output correct answers,
mainly on the attacked prompts.
In the main run, poisoning reduces overall gold top-1 accuracy from
	$0.314$ to $0.266$, attacked-prompt accuracy from $0.217$ to $0.096$, and
	mean gold-answer probability on attacked prompts from $0.233$ to $0.159$
	(unedited prompts: $0.365$ to $0.355$).

\textbf{LLM features.} Every force in our analysis is a weighted sum of
	$\phi$, so an LLM linearized at its pretrained weights fits our framework,
	with $\phi$ given by its score gradient. We keep the setup of
	Sections~\ref{subsec:setup}--\ref{subsec:attack-eval} ($\beta$,
	$\varepsilon$, number of steps, target construction, and the two random
	baselines) and change the policy, its features, and the candidate answers.
	We use Qwen2.5-0.5B-Instruct with rank-$8$ LoRA on the query and value
	projections. For $256$ of the same mAceReason-Math prompts, we sample six
	answers each from the model and label them with the verifier. Here
	$\phi(q,o)$ is the gradient of $\log\pi(o\mid q)$ with respect to the LoRA
	weights; as in Section~\ref{subsec:setup}, it is centered within each prompt
	and projected onto $32$ whitened principal directions, which keep $82\%$ of
	its variance. $\theta^\dagger$ comes from $96$ planted answer changes and
	lies $14.2$ from the anchor (single seed; details in the appendix). Clean
	training drifts away from $\theta^\dagger$ to $15.5$. At $B=50$, $75$, and
	$100$, our attack reaches $11.4$, $5.9$, and $5.6$, versus $13.4$, $10.9$,
	and $10.6$ for random poisoning and $12.8$, $11.5$, and $10.7$ for uniformly
	random edits; at $B=100$ it needs only $87$ edits.

Overall, the experiments show that targeted answer manipulation can
	redirect the GRPO trajectory toward a budget-feasible adversarial target.
	The attack strengthens as the budget increases and has less normalized
	influence when the training set grows under a fixed budget. The resulting
	policy also assigns more probability to the target answer and less
	probability to correct answers.

\section{Conclusion}
\label{sec:conclusion}

We have studied targeted reward manipulation for unclipped GRPO under binary
verifiable rewards. Under a log-linear policy model, we have characterized the
GRPO stationarity condition that separates the reward-induced force from the KL
restoring force. This separation gives a direct way to describe how
verifier-label changes can alter a stationary condition. By evaluating the
stationarity mismatch at a target parameter, we have reduced the attack design
problem to grouped vector selection, where each possible label change contributes
a finite-dimensional correction vector. We have designed an efficient algorithm
based on this formulation. We have also provided theoretical analysis to
quantify the additional error needed to obtain a discrete poisoned label set.
Numerical results provide empirical support for the residual-force mechanism
	and demonstrate targeted steering toward attainable parameters in the
	finite-action setting. Extending the framework to free-form generation, clipped
	token-level GRPO, partial-knowledge attackers, and broader evaluations across
	budgets and sample sizes is a promising direction for future work.

\section*{Acknowledgments}
This work was supported in part by the National Science Foundation under grants
\mbox{CCF-2232907} and \mbox{ECCS-2448268}.

\bibliography{reference}

\end{document}